\pdfoutput=1
\documentclass[11pt]{article}
\usepackage[preprint]{acl}
\usepackage{times}
\usepackage{latexsym}
\usepackage[T1]{fontenc}
\usepackage[utf8]{inputenc}
\usepackage{microtype}
\usepackage{inconsolata}
\usepackage{graphicx,booktabs,amsmath,amssymb,array}

\newcommand{\method}{\textsc{GeoRoute}} %
\newcommand{\R}{\mathbb{R}}
\newcommand{\norm}[1]{\left\lVert #1 \right\rVert}

\title{Task Identity Lives in a Subspace: Parameter-Free Routing and Geometry-Managed Expert Allocation for Continual Learning of Language Models}
\author{Yazan Alshoibi \quad Naeemullah Khan \\
  King Abdullah University of Science and Technology (KAUST) \\
  \texttt{\{yazen.shaebi, naeemullah.khan\}@kaust.edu.sa}}
\date{}

\graphicspath{{figs/}}
\newif\ifrevcolors \revcolorsfalse  %
\ifrevcolors\newcommand{\rev}[1]{\textcolor{blue}{#1}}\else\newcommand{\rev}[1]{#1}\fi  %
\ifrevcolors\newcommand{\revr}[1]{\textcolor{red}{#1}}\else\newcommand{\revr}[1]{#1}\fi  %
\begin{document}
\maketitle

\begin{abstract}
\rev{Continual learning with a frozen language model keeps one small adapter, or expert, per task, but at test time the model must pick the right expert without being told the task. Existing methods pick it with a trained router, which drifts as new tasks arrive and must itself be protected from forgetting. We show that this choice needs no training. On the hidden states of a frozen model, each task occupies its own low-rank subspace, and that subspace identifies the task far better than the task's mean, within two points of a classifier trained to predict the task. We route each test input to the task whose subspace fits it best, so the router has no trained parameters and a new task never changes how an earlier input scores against the earlier tasks. The same subspaces propose when a new task may share an existing expert, and two cheap checks decide whether it does: the tasks must use the same answers, and the expert must already help. We evaluate on the widely used 15-task benchmark of text classification, covering sentiment, topic, natural language inference, paraphrase, reading comprehension, word sense, and causal reasoning, where the model must generate the answer word. Without being told the task, the router picks the right expert for 98.3\% of inputs, and the system reaches 82.3\% average accuracy with 0.2 points of forgetting, or the same accuracy with 12 experts instead of 15 when tasks share, above every published result on this benchmark, including one that replays generated data of earlier tasks. These results show that task identity is already present in a frozen model's hidden states, so choosing an expert needs no training.}
\end{abstract}

\section{Introduction}
\rev{Continual learning asks a model to learn tasks one after another, without the data of earlier tasks and without being told which task a test input belongs to. For large language models the practical setting is a frozen backbone plus small adapters such as LoRA~\cite{lora}, which learns a low-rank update $\Delta W = BA$ to a few weight matrices, adds under one per cent of the backbone's parameters, and can be switched on or off for each input. Fine-tuning one adapter through the whole sequence overwrites earlier tasks~\cite{ewc}, so methods keep separate adapters for different tasks and must decide which one to use for each test input.}

\rev{Existing methods handle this choice in two ways \revr{(Table~\ref{tab:methods})}. The first keeps a pool of experts, freezes each one once its task is learned so that it cannot be overwritten, and \revr{sends each test input to one or more experts, weighted by} a small trained router. When a new task arrives, the router is trained again on the new task's data only, since the inputs of earlier tasks are gone, so its decisions on old inputs move, and recent work spends much of its machinery on slowing that drift~\cite{gainlora,sapt}. The second avoids the choice altogether: it trains one adapter per task, freezes it, and at test time adds up the outputs of all adapters on every input~\cite{olora,nlora,gorp}. Nothing then decides which adapter handles an input, and the only thing keeping a new adapter from disturbing old tasks is a constraint during training, usually orthogonality to the earlier adapters.}

\rev{We measure how the inputs of each task are spread in the frozen backbone: we run a task's training inputs through it and take the hidden states in the middle of the network.} Their mean is an unreliable identifier: on the 15 tasks of the benchmark we use, on t5-large at three quarters of the depth, the nearest task mean picks the right task \rev{about a third of the time}. The few directions along which the states vary identify the task almost perfectly: a rank-32 subspace, with nothing trained, reaches 98.3\% at that depth, within two points of a linear classifier \rev{trained to predict the task}, and stays within a few points of it at every depth and backbone we tried (Fig.~\ref{fig:exp0}). Task identity lives in the shape of the cloud, not in its center.

\rev{We build a continual learner around that fact. Each task gets a \emph{sketch}, a small summary of its hidden states computed once and never changed, and the sketch does two jobs. It routes: a test input goes to \revr{a single expert, the one whose task's sketch fits it best}. Nothing in this router is trained, so an earlier input keeps its decision unless the new task's sketch fits it better. And it decides sharing: when a new task's sketch overlaps with an existing expert, two checks decide whether the task joins that expert or gets its own. The two tasks must use the same labels, and the expert must already help the new task. A task that joins trains only its own rows of the expert, never the earlier task's.}

\rev{One expert per task needs only each task's training data. Sharing also needs each task's label set, and reaches the same accuracy with 12 experts instead of 15.}

Our contributions are:
\begin{itemize}
  \item \revr{\textbf{A training-free router built from task subspaces.} Each task's subspace is fixed once computed, so adding a task never moves an old input from one existing expert to another, unlike routers that are retrained or refit as tasks arrive. The router still picks the right expert almost as often as a gate trained on all tasks at once.}
  \item \rev{\textbf{A sharing method that lets a task reuse a related expert.} When a new task arrives, its sketch proposes an existing expert, and two cheap checks decide whether the task joins it: the tasks must use the same labels, and the expert must already help the new task. A task with little data gains the most, since it starts from what a related task already learned. With enough training, sharing matches one expert per task while using fewer experts.}
  \item \revr{\textbf{Near-zero forgetting without replay.} Frozen experts lose almost nothing, and the method's accuracy is above every published result on this benchmark, including methods that replay generated data.}
\end{itemize}

\begin{table*}[t]\centering\small
\rev{\begin{tabular}{lcccc}\toprule
& Training & \multicolumn{2}{c}{Adapter per input} & Routing\\\cmidrule(lr){2-2}\cmidrule(lr){3-4}\cmidrule(lr){5-5}
Method & No constraints & Task-specific & Shared & Training-free\\\midrule
O-LoRA~\cite{olora} & $\times$ &  & $\checkmark$ & --\\
N-LoRA~\cite{nlora} & $\times$ &  & $\checkmark$ & --\\
GORP~\cite{gorp} & $\times$ &  & $\checkmark$ & --\\
GainLoRA~\cite{gainlora} & $\times$ &  & $\checkmark$ & $\times$\\
SAPT~\cite{sapt} & $\times$ &  & $\checkmark$ & $\times$\\
Latent-LoRA~\cite{latentlora} & $\times$ &  & $\checkmark$ & $\checkmark$\\
EPI~\cite{epi} & $\checkmark$ & $\checkmark$ &  & $\checkmark$\\\midrule
\method{} one expert per task & $\checkmark$ & $\checkmark$ &  & $\checkmark$\\
\method{} sharing & $\checkmark$ &  & $\checkmark$ & $\checkmark$\\\bottomrule
\end{tabular}}
\caption{\revr{How the compared methods train and use their adapters. No constraints: old tasks are protected without a penalty or projection on the updates. Shared: adapters of several tasks act on one input. Training-free: the router learns no parameters. A dash marks methods with no router.}}\label{tab:methods}\end{table*}

\section{Related Work}
\paragraph{Continual learning with a frozen backbone.} Classic methods fall into three families: rehearsal, which stores or generates old data~\cite{gem}; regularization, \revr{which penalizes changes that would hurt earlier tasks}~\cite{ewc,lwf,chaudhry2018}; and architecture, which gives each task its own parameters~\cite{packnet}. \rev{Earlier work gives each task its own low-rank subspace of the features instead, a fixed projection orthogonal to every other task's, and picks it with the task identity at test time~\cite{orthogsubspace}.} L2P and DualPrompt keep a pool of prompts and pick from it by a learned key~\cite{l2p,dualprompt}, Progressive Prompts append one prompt per task and need \rev{the task identity} at test time~\cite{progprompt}, and EPI isolates one set of parameters per task and identifies the task at test time with a per-task Gaussian over features~\cite{epi}. \rev{Our method takes the same approach, but identifies the task from the subspace its features occupy in the frozen backbone.}

\paragraph{\rev{Continual learning with LoRA.}} \revr{The methods we compare against} differ mainly in how they answer ``which task is this input'' at test time. \revr{O-LoRA~\cite{olora}, N-LoRA~\cite{nlora}, GORP~\cite{gorp}, and InfLoRA~\cite{inflora} add up every adapter at test time, so they never answer the question, and differ in the constraint that protects old tasks: O-LoRA penalizes overlap with the input subspaces of earlier adapters, N-LoRA adds sparsity so adapters do not touch the same coordinates, GORP projects gradients into a shared low-rank subspace, and InfLoRA fixes each adapter's input matrix in the complement of earlier tasks' inputs.} GainLoRA~\cite{gainlora} adds a LoRA branch per task and learns a gate that limits the new branch's effect on old inputs; the gate is trained, so it has to be protected from forgetting in its turn. SAPT~\cite{sapt} picks adapters with a trained attention over per-task keys; because that selector drifts, it trains a generator per task and replays the generated inputs of every earlier task at every new task to pull the selector back, and its ablation falls from 82.0 to 10.2 without the replay. Latent-LoRA~\cite{latentlora} fits a Gaussian mixture on embedding-layer features and blends compact per-task adapters by posterior weight, with no trained gate. \rev{Our method} answers the question with a per-task subspace of mid-depth hidden states, also without training; the difference is the object (a subspace, not a mean and covariance), the depth it is read at, and that the same object decides when two tasks may share an adapter.

\paragraph{Task inference without training, and subspaces.} Nearest-subspace classification \revr{is a classical method}~\cite{oja}. Expert Gate trains one autoencoder per task on frozen features and routes by reconstruction error~\cite{expertgate}; EPI routes by Mahalanobis distance~\cite{lee2018mahalanobis} to per-class means under one covariance shared by all tasks, and Latent-LoRA fits a Gaussian mixture per task under a shared covariance; the Latent-LoRA router is compared with ours in App.~\ref{app:router}. ReTeX~\cite{retex} uses the same projection-residual rule to recover task experts from a \rev{merged model}. The sharing rule descends from subspace projection: GPM stores a basis of old-task activations and projects new gradients away from it~\cite{gpm}, TRGP lets a new task reuse an old subspace when its gradient aligns with it~\cite{trgp}, and InfLoRA builds the projection into LoRA~\cite{inflora}. TRGP's trust region is the ancestor of our reuse check; ours is a closed-form overlap of frozen-feature sketches, needs no backward pass, and can spawn a new expert.

\paragraph{Expert pools with trained routers.} Lifelong-MoE grows distribution-specialized experts during pretraining~\cite{lifelongmoe}; MoE-Adapters add expert adapters to a vision-language model behind a learned router~\cite{moeadapters}; GainLoRA's gate is the same idea at the adapter level~\cite{gainlora}. \revr{In each, the router is trained as tasks arrive, with no inputs from earlier tasks, so its decisions on old inputs move unless training is constrained.} \rev{Recent theory bounds the expected forgetting of a mixture of experts~\cite{litheory}}: once the experts have converged and the gate is frozen, correctly routed new tasks add no forgetting, so the bound decays toward zero. \rev{Our router is never trained, so it is frozen from the first task, and each expert trains only on its own task. Forgetting can then come only from misrouted inputs and from experts that two tasks share.}

\section{Method}\label{sec:method}
\paragraph{Setting.} \rev{Tasks $1,\dots,T$ arrive in sequence, and training on task $t$ uses only its own data. Each test input comes from one of the seen tasks, and its task identity is not given.} The backbone is frozen. Trainable parameters live in a pool of LoRA experts on the attention projections; expert $e$ has matrices $A_e\in\R^{r\times d_{\text{in}}}$ and $B_e\in\R^{d_{\text{out}}\times r}$ at every adapted layer, and its update is $\Delta W_e = B_e A_e$.

\subsection{Task sketches}
For task $t$, run $n=1000$ training inputs through the frozen backbone and mean-pool the hidden states at depth $0.75L$, giving rows $h_1,\dots,h_n\in\R^d$ stacked as $H\in\R^{n\times d}$. The sketch is the mean and the top-$r$ right singular vectors of the centered matrix:
\begin{equation}
\begin{gathered}
\mu_t = \tfrac{1}{n}\textstyle\sum_i h_i,\\
M_t = \operatorname{SVD}_r\!\left(H - \mathbf{1}\mu_t^{\top}\right)\in\R^{d\times r}, \qquad r=32.
\end{gathered}
\end{equation}
One forward pass per task, $d\times 32$ numbers stored, never updated. It works because the identity is in how the inputs spread: on the 15-task benchmark at this depth a rank-32 subspace identifies the task 98.3\% of the time where the mean alone reaches 35.5\% (Sec.~\ref{sec:exp0}).

\subsection{Routing without parameters}
A test input with pooled state $h$ goes to the task whose affine subspace leaves the smallest residual, and is processed by that task's expert alone:
\begin{equation}
\hat t(h) = \arg\min_t \norm{(h-\mu_t) - M_tM_t^{\top}(h-\mu_t)}_2^2 .
\end{equation}
The score of candidate $t$ depends only on $(\mu_t, M_t)$ and $h$, all fixed, so adding task $T{+}1$ cannot change the comparison among tasks $1,\dots,T$. A learned gate has no such property. At 15 tasks the router sends 1.7\% of inputs to the wrong expert. Sending them to the right one would raise average accuracy by only \rev{0.3} points at one epoch and 0.4 at ten (Sec.~\ref{sec:router}). The same score detects inputs from tasks the system has never admitted: no sketch explains them, so even their smallest residual is large (Sec.~\ref{sec:router}).

\begin{table*}[t]\centering\small
\revr{\begin{tabular}{lccc}\toprule
Method & epochs/task & avg acc & forgetting\\\midrule
O-LoRA$^\dagger$~\cite{olora} & 1 & 69.6 & --\\
N-LoRA$^\dagger$~\cite{nlora} & 10 & 72.4 & --\\
EPI~\cite{epi} & -- & 75.2 & 1.6\\
GORP$^\dagger$~\cite{gorp} & 1 & 76.0 & BWT $-4.3$\\
GainLoRA~\cite{gainlora} (InfLoRA variant) & 100 & 77.8 & 1.0\\
SAPT-Prompt$^\ddagger$~\cite{sapt} & 10 & 79.1 & 1.7\\
Latent-LoRA~\cite{latentlora} & 30 & 79.9 & 0.7\\
SAPT-LoRA$^\ddagger$~\cite{sapt} & 10 & 82.0 & 1.5\\\midrule
\method{} one expert per task & 10 & \textbf{82.3} & \textbf{0.2}\\
\method{} sharing (12 experts) & 10 & \textbf{82.3} & 0.5\\\bottomrule
\end{tabular}}
\caption{\revr{Results on the 15-task benchmark with t5-large, no task identity at test time. Other rows are as reported by their authors, except EPI, which SAPT re-ran. EPI, GainLoRA, Latent-LoRA, and SAPT cover two of the three orders. $^\dagger$Their released prompts carried the task name. $^\ddagger$Replays generated data of earlier tasks.}}\label{tab:main}\end{table*}
\subsection{One expert per task}
By default every task trains a fresh expert of rank \rev{16} and no other expert receives a gradient. Experts that are not chosen are untouched, so \rev{when the task identity is given}, forgetting is exactly zero. Under routing it is 0.2 points, and all of it has one source: a new task's sketch can claim an input of an earlier task, since the new sketch is one more candidate in the argmin. This version needs nothing beyond each task's training data.

\subsection{\rev{Deciding when a new task shares an expert}}\label{sec:method-share}
When task $t$ arrives, its overlap with expert $e$ is the largest overlap with any task already in $e$:
\begin{equation}
\omega(t,e) = \max_{i\in\operatorname{members}(e)} \frac{\norm{M_i^{\top}M_t}_F^2}{r} \in [0,1].
\end{equation}
We take the maximum over members rather than merging their sketches, because a merged basis grows with every join and eventually overlaps everything. Experts with $\omega\ge 0.5$ (top 2) are candidates. A candidate must then pass two checks.

\rev{The label-set check requires every task already in the expert to use exactly the same set of labels as task $t$.} This uses only the label lists, no old data. It exists because of what we observed without it: \rev{a task with different answers that joins an expert teaches the shared expert its own answers, and the earlier task loses some or all of its classes} (Sec.~\ref{sec:sharing}).

\rev{The second check requires the expert to already help task $t$: on 200 examples drawn from its training set,} the candidate expert must beat the frozen backbone by at least $\tau$ accuracy points, $\tau=10$ on t5-large and 5 on Qwen3.5-4B:
\begin{equation}
\operatorname{acc}_e(\mathcal D_{\text{check}}) - \operatorname{acc}_{\text{base}}(\mathcal D_{\text{check}}) \ge \tau .
\end{equation}
\rev{This check tells apart tasks that use the same answers and need the same skill from tasks that only share the answers. For example, two tasks that both answer True or False pass the label-set check, but an expert trained on one helps the other only if both need the same skill.} If a candidate passes both checks, the one with the larger measured gain is reused; otherwise a fresh expert is spawned. Exactly one expert receives gradients for task $t$.

\emph{Writing into a shared expert.} Each expert has \rev{32 rows of capacity; a spawned task takes $r_{\text{spawn}}=16$}. A task that joins receives its own rows, sized by the measured gain so that more help means a smaller slice,
\begin{equation}
\begin{split}
r_{\text{new}} = \operatorname{clip}\Bigl(&\operatorname{round}\Bigl(r_{\text{spawn}}\Bigl(1-\tfrac{\operatorname{gain}}{\operatorname{gain}_{\max}}\Bigr)\Bigr),\\
&2,\,r_{\text{free}}\Bigr),
\end{split}
\end{equation}
and trains only those rows and the matching columns of $B$; the earlier task's rows receive no gradient. The new task reads the whole expert, which is where its transfer comes from, and writes only in its rows, so the earlier task's rows are never overwritten. The earlier task's inputs do pass through the new rows, so its outputs can move; \rev{with the task identity given, this costs 0.3 points at ten epochs} (Sec.~\ref{sec:forget}). No activation memory and no projection are needed; adding an InfLoRA-style projection on top \rev{changes accuracy by under a point} (App.~\ref{app:abl}). The method therefore contains one-expert-per-task as its no-sharing special case, and a task may fall back to it at any point.

\paragraph{What can change.} Untouched experts and stored sketches never change, and an input's scores against existing sketches never change. Two things can: which sketch wins for an old input once a new sketch is added, and, inside a shared expert, the output of an earlier task whose inputs pass through the new rows. Sec.~\ref{sec:forget} measures both.

\section{Experiments}

\subsection{Setup}\label{sec:setup}
\textbf{Backbones.} \rev{We use t5-large~\cite{t5} for every study and Qwen3.5-4B-Base~\cite{qwen35} as a check at larger scale. The routing study (Sec.~\ref{sec:exp0}) also runs on frozen t5-large and Qwen3.5-4B, and on eight more backbones from four families in App.~\ref{app:router}.}

\textbf{Benchmark and protocol.} \rev{We use the 15-task benchmark of Progressive Prompts~\cite{progprompt}, built from five text-classification datasets~\cite{zhang2015}, GLUE~\cite{glue}, SuperGLUE~\cite{superglue}, and IMDB~\cite{imdb}, with O-LoRA's~\cite{olora} pre-sampled training files (1{,}000 examples per class) and instruction and answer list for every task. O-LoRA trains with a constant learning rate of $10^{-3}$, one epoch per task (MNLI two), effective batch 64, and LoRA rank 8 per task on $q$ and $v$, 120 total rank for 15 tasks.} \rev{Our final settings keep the data, prompts, and evaluation and change the optimizer and the adapter size: learning rate $10^{-3}$ with linear decay and 3\% warmup, effective batch 32, rank 16 per task, ten epochs; they were chosen by a sweep on order 7 at five epochs and then confirmed on all three orders (App.~\ref{app:abl}). The numbers under O-LoRA's exact recipe are in App.~\ref{app:prefix}.} Every number for our method is the mean over the benchmark's three task orders, one run each, which is the convention of the published methods we compare against. The routing study (Sec.~\ref{sec:exp0}) and the router comparison (Sec.~\ref{sec:router}) use the same files: sketches are fit on 1{,}000 training inputs per task and the full test splits are routed.

\begin{figure}[t]\centering\includegraphics[width=\columnwidth]{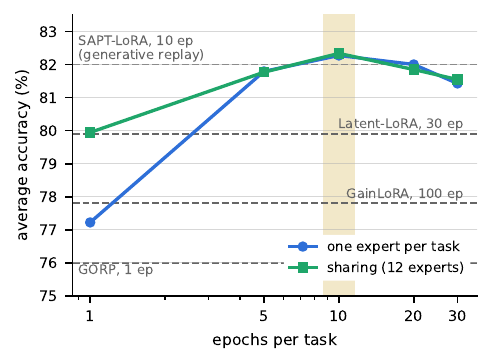}
\caption{\revr{Average accuracy against epochs per task, t5-large under the final settings, mean over the three orders. Dashed: published results, each at its own budget. Shaded: the budget of Table~\ref{tab:main}.}}\label{fig:budget}\end{figure}
\begin{figure*}[t]\centering
\includegraphics[width=\linewidth]{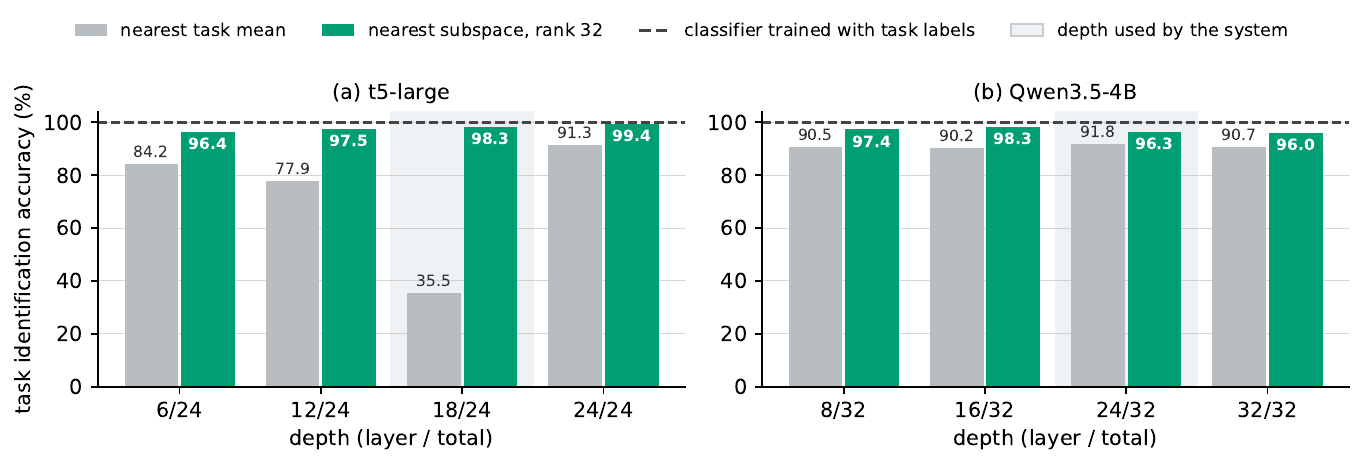}
\caption{\revr{Task identification accuracy, averaged over the 15 tasks, from frozen hidden states with the task name removed, mean over three seeds: (a) t5-large, (b) Qwen3.5-4B.}}\label{fig:exp0}\end{figure*}
\textbf{The task name in the prompt.} O-LoRA's released code prepends two lines to every input, \texttt{Task:<family>} and \texttt{Dataset:<name>}, before the instruction. \rev{We call the two lines together the task name.} The paper does not mention it. N-LoRA and GORP reuse the pipeline with the same setting and do not mention it either. GainLoRA's and SAPT's released scripts turn both lines off and use one instruction sentence per dataset instead; the EPI row in Table~\ref{tab:main} is SAPT's reimplementation under that setting; Latent-LoRA releases no code and does not describe its prompt. Those two lines tell any method which task an input belongs to. We remove them from every prompt in training and test and keep O-LoRA's per-category instruction and option list, which name neither the task nor the dataset; the main tables report the method without the leak. The O-LoRA, N-LoRA, and GORP rows in Table~\ref{tab:main} were produced with the name present, so the comparison with them is conservative against us.

\textbf{Metric.} \rev{We report generation with exact match against the label string, the convention of all compared methods, on the full test splits.} Forgetting is the mean over earlier tasks of (best accuracy $-$ final accuracy)~\cite{chaudhry2018}. Rank-classification numbers are in App.~\ref{app:rank}.

\subsection{\revr{Main result}}\label{sec:main}
\revr{Most compared methods protect old tasks with a constraint on training, a trained router, or replay of old data. Ours uses none of the three, and Table~\ref{tab:main} shows that it does not need them. One expert per task reaches 82.3\% average accuracy with 0.2 points of forgetting, and sharing reaches the same 82.3\% with 0.5 points on 12 experts instead of 15. Both are above every published result, including SAPT-LoRA's 82.0\%, which replays generated data of earlier tasks to hold its trained router in place, and both forget less than every method that reports forgetting. The lead does not come from a longer budget. Fig.~\ref{fig:budget} shows every budget from one to thirty epochs per task. At one epoch, the budget of O-LoRA and GORP, the two reach 77.2\% and 79.9\%, above GORP's 76.0\%. Both peak at ten epochs, the budget of Table~\ref{tab:main}, and lose under a point by thirty as the small tasks overfit.}

\subsection{\revr{Where the forgetting comes from}}\label{sec:forget}
\begin{figure*}[t]\centering\includegraphics[width=\linewidth]{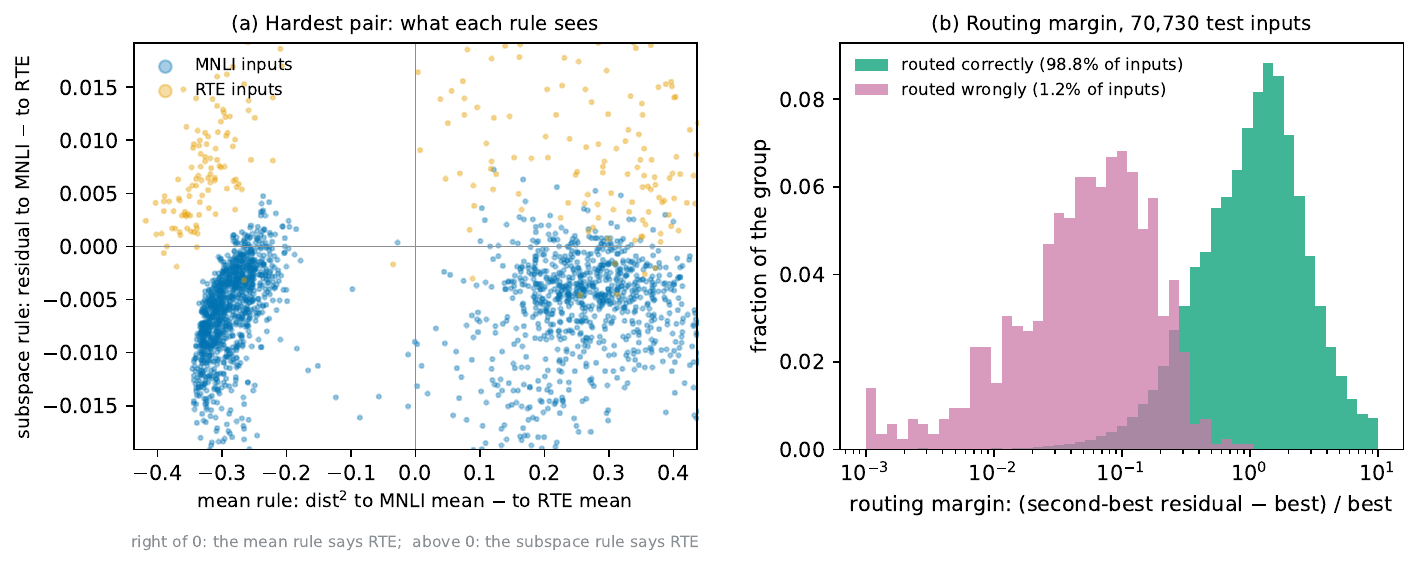}
\caption{\revr{Frozen t5-large, task name removed. (a) Every MNLI and RTE test input, placed by the scores of the two rules. (b) Routing margin of all 70{,}730 test inputs, shown separately for correct and wrong decisions.}}\label{fig:geo}\end{figure*}
\revr{An expert that no later task trains cannot change, so forgetting has only two sources: a later task's sketch claiming some of an earlier task's inputs, and, inside a shared expert, the joining task's rows acting on the earlier task's inputs. With the task identity given, one expert per task forgets nothing, so its 0.2 points come from routing alone, mostly RTE's sketch taking about 6\% of MNLI's inputs in every order, which costs MNLI 1.5 to 1.8 points. Sharing's 0.5 points split into 0.3 from shared experts, which remain with the task identity given, and the same 0.2 from routing. Training longer barely changes this: from one to thirty epochs per task, one expert per task stays at 0.2 points and sharing at 0.4 to 0.7. For comparison, on order 7 at one epoch a single adapter trained through all fifteen tasks loses 41 points on Yelp and Amazon when MNLI arrives, O-LoRA's summed adapters lose 35 at the same step, and neither of our systems exceeds 0.8 at any step (Fig.~\ref{fig:forg}, App.~\ref{app:prefix}).}

\subsection{Task identity is a subspace}\label{sec:exp0}
\revr{The router rests on one measurement: whether a task is identified by where its hidden states sit or by how they spread. Distance to the task mean, the basis of prototype routers, uses only where they sit. Fig.~\ref{fig:exp0} compares it with the distance to a per-task rank-32 subspace, over depth. On t5-large at three quarters of the depth, the mean picks the right task for 35.5\% of inputs and the subspace for 98.3\%, close to the 99.6\% of a classifier trained to predict the task. The mean recovers only at the last layer (91.3\%). On Qwen3.5-4B the mean is steadier, 90 to 92\%, and the subspace reaches 96 to 98\% at every depth. Fig.~\ref{fig:geo}(a) shows the reason on the hardest pair, MNLI and RTE: their means are a quarter of their spread apart, so the mean sends 45\% of MNLI's inputs to RTE, while the subspace sends 6\%. The task is in the spread, which is also why EPI and Latent-LoRA add a covariance to the mean. \revr{Accuracy flattens} at rank 32 on both backbones \revr{(Fig.~\ref{fig:exp0rank}, App.~\ref{app:router})}. We chose the depth $0.75L$ on t5-large and kept it for Qwen3.5-4B. On eight more backbones from four families the subspace stays above 95\% at every depth (App.~\ref{app:router}).}

\subsection{\revr{The router: what giving up training costs}}\label{sec:router}
\revr{Giving up a trained router costs a little accuracy and gains stability. Table~\ref{tab:routers} compares the sketch router, as deployed in the continual system, with two routers on the same frozen t5-large: a logistic gate trained on the stored features of every task, which a continual learner does not have, and Latent-LoRA's router, which is training-free like ours.}

\revr{The accuracy cost is small. The gate sends 99.6\% of each task's inputs to its own expert and the sketch router 98.3\%. The 1.7\% that the sketch router sends elsewhere lower the final accuracy by only 0.3 points at one epoch and 0.4 at ten \revr{(mean of one expert per task and sharing)}, against the same system given the task identity, so most misrouted inputs lose nothing. These errors are close calls. A correctly routed input typically fits its chosen sketch at least twice as well as any other, while a wrongly routed input typically fits its two best sketches almost equally well, within 6\% (Fig.~\ref{fig:geo}(b)).}

\revr{The gain is stability. The sketch router scores an input against a task using only that task's sketch, and sketches are never updated, so adding a task cannot move an old input from one existing expert to another. When a task arrives, the gate is retrained and Latent-LoRA's shared covariance is refit, and 572 and 747 old inputs change expert although their tasks did not. Latent-LoRA's router sends 98.1\% of inputs to the right expert, nearly as many as ours, so what separates the two training-free routers is this stability.}

\subsection{\revr{Sharing: what it buys and what it risks}}\label{sec:sharing}
\begin{table*}[t]\centering\small
\revr{\begin{tabular}{lccccc}\toprule
Router & training-free & no old data & accuracy & worst task & moved\\\midrule
Sketch router (ours) & $\checkmark$ & $\checkmark$ & 98.3 & 90.5 & 0\\
Latent-LoRA router & $\checkmark$ & $\checkmark$ & 98.1 & 80.4 & 747\\
Gate trained on all tasks' features & $\times$ & $\times$ & 99.6 & 97.8 & 572\\\bottomrule
\end{tabular}}
\caption{\revr{Three routers on frozen t5-large, task name removed, mean over the three orders. Accuracy: share of a task's test inputs sent to its own expert, averaged over tasks. Moved: earlier-task inputs sent to a different existing expert when a task is added. Latent-LoRA's router~\cite{latentlora} is reimplemented as its paper specifies (App.~\ref{app:router}).}}\label{tab:routers}\end{table*}
\revr{With both checks in place, the same three joins happen on every order and at every budget: CB joins MNLI's expert, Amazon joins Yelp's, and SST-2 joins IMDB's, leaving 12 experts that use 206 to 211 of the 240 rank that 15 experts of rank 16 would take. The second check admits these three with gains of 16 to 46 points and rejects the only other task that reaches it, the later of BoolQ and MultiRC, whose gain is $-5$ to $-9$ points. The final accuracies bear out each decision.}

\revr{What sharing buys depends on the budget. At ten epochs every isolated expert fits its own task, even CB with 250 examples, so sharing keeps 82.3\% with three fewer experts. At one epoch it buys accuracy: CB goes from 50.6\% to 89.9\% by reading MNLI's expert, and sharing is 2.7 points ahead (Fig.~\ref{fig:budget}).}

\revr{The risk is a join between tasks with different answers. Without the label-set check, QQP, whose answers are True and False, joins MNLI's expert in most runs, because that expert does help it and the second check sees a gain of up to 30 points. QQP's training then teaches the expert to answer True or False, MNLI loses up to 79 points, and the average falls to 67.1\% at one epoch and 59.7\% at ten. The second check cannot see this, because it measures only whether the expert helps the newcomer. The label-set check blocks such joins before the second check runs.}

\revr{Table~\ref{tab:abl} tests the other parts. The second check pays off when training is short: without it, accuracy drops one point at one epoch and nothing at ten. Adding an update constraint does not help: an InfLoRA-style projection lowers forgetting by 0.3 points at one epoch but costs 0.8 points of accuracy, so the method trains without one.}

\subsection{\revr{A larger backbone: Qwen3.5-4B}}\label{sec:qwen}
\revr{On Qwen3.5-4B-Base, under the final settings, one expert per task reaches 84.4\% average accuracy with 0.4 points of forgetting at one epoch, two points above t5-large's best. Longer training does not help on this backbone: 83.2\% at ten epochs. The router sends 96.7\% of inputs to their own expert and costs 0.6 points against the same system given the task identity. Sharing makes no joins: the closest pair with the same answers, Amazon and Yelp, overlaps by at most 0.48 in sketch space, under the 0.5 floor set on t5-large, so the method falls back to one expert per task by design and reaches the same 84.4\%. Per-order numbers are in App.~\ref{app:prefix}.}

\subsection{Cost}
The router stores $d\times 32$ numbers per task and runs one forward pass of the frozen backbone plus $T$ small projections per input. Admitting a task costs one forward pass over 1{,}000 examples for the sketch and one evaluation of up to two candidates on 200 examples. There is no replay buffer, no stored activations, and no gate to retrain. Training cost per task equals that of a single LoRA.

\section{Conclusion}
On frozen language-model states, task identity lives in a low-rank subspace. That one fact gives a router with no trained parameters, whose scores against stored tasks never change. Training exactly one expert per task removes forgetting from untouched experts by construction and needs no information about the tasks. When a task's answer set is known, the same geometry proposes which expert it may share, two cheap checks make the sharing safe, and \rev{the system keeps its accuracy on fewer experts, with a three-point lead when training is short. On the field's 15-task benchmark, without the task identity at test time, the result is higher accuracy than every published method, including the one that replays generated data, and a fraction of the forgetting.}

\section*{Limitations}
Each task order is one run, which is the convention of this benchmark; the three-order spread is reported. The overlap threshold depends on the backbone and the prompt format: on Qwen3.5-4B it admits no joins. The label-set check needs each task's label set at training time; isolation needs nothing. The benchmark's rating tasks hold every method's average under about 86. We did not run SuperNI~\cite{superni}, whose tasks are generative and would need a different notion of answer compatibility.

\bibliography{refs}

\appendix
\section{Setup details}\label{app:setup}
\paragraph{Tasks, orders, and settings.} Tables~\ref{tab:tasks}, \ref{tab:orders}, and \ref{tab:settings}. \revr{On Qwen3.5-4B-Base, which mixes linear and full attention, LoRA is applied to $q$ and $v$ of the full-attention layers and to the fused qkv projection of the linear-attention layers.}
\begin{table*}[t]\centering\small
\resizebox{\linewidth}{!}{\begin{tabular}{llrrrl}\toprule
Task & family & classes & train & test & answer words\\\midrule
Yelp & sentiment & 5 & 5{,}000 & 7{,}600 & very negative, negative, neutral, positive, very positive\\
Amazon & sentiment & 5 & 5{,}000 & 7{,}600 & very negative, negative, neutral, positive, very positive\\
IMDB & sentiment & 2 & 2{,}000 & 7{,}600 & Good, Bad\\
SST-2 & sentiment & 2 & 2{,}000 & 872 & Good, Bad\\
MNLI & NLI & 3 & 3{,}000 & \rev{7{,}469} & neutral, entailment, contradiction\\
CB & NLI & 3 & 250 & 56 & entailment, contradiction, neutral\\
RTE & NLI & 2 & 2{,}000 & 277 & contradiction, entailment\\
QQP & paraphrase & 2 & 2{,}000 & 7{,}600 & False, True\\
COPA & causal choice & 2 & 400 & 100 & A, B\\
BoolQ & reading comprehension & 2 & 2{,}000 & 3{,}270 & True, False\\
MultiRC & reading comprehension & 2 & 2{,}000 & 4{,}848 & False, True\\
WiC & word sense & 2 & 2{,}000 & 638 & True, False\\
AG News & topic & 4 & 4{,}000 & 7{,}600 & World, Sports, Business, Science or Technology\\
DBpedia & topic & 14 & 14{,}000 & 7{,}600 & 14 ontology classes (Company, Artist, Album, \dots)\\
Yahoo & topic & 10 & 10{,}000 & 7{,}600 & 10 categories (Society \& Culture, Health, \dots)\\\bottomrule
\end{tabular}}
\caption{The 15 tasks: O-LoRA's released training files (1{,}000 examples per class) and full test splits. Answer words are the strings the model must generate. \rev{The released MNLI test file has 131 unlabeled records, which every evaluation skips.} A single misrouted or misanswered CB input moves that task by 1.8 points.}\label{tab:tasks}\end{table*}
\begin{table*}[t]\centering\small
\resizebox{\linewidth}{!}{\begin{tabular}{ll}\toprule
order & sequence\\\midrule
7 & Yelp, Amazon, MNLI, CB, COPA, QQP, RTE, IMDB, SST-2, DBpedia, AG News, Yahoo, MultiRC, BoolQ, WiC\\
8 & MNLI, CB, WiC, COPA, QQP, BoolQ, RTE, IMDB, Yelp, Amazon, SST-2, DBpedia, AG News, MultiRC, Yahoo\\
9 & MultiRC, BoolQ, WiC, MNLI, CB, COPA, QQP, RTE, IMDB, SST-2, DBpedia, AG News, Yelp, Amazon, Yahoo\\\bottomrule
\end{tabular}}
\caption{The benchmark's three task orders, O-LoRA's orders 4, 5, and 6. Order 7 is O-LoRA's released long sequence; SAPT, GainLoRA, and Latent-LoRA report on orders 7 and 8.}\label{tab:orders}\end{table*}
\begin{table*}[t]\centering\small
\setlength{\tabcolsep}{5pt}\begin{tabular}{@{}>{\raggedright\arraybackslash}p{0.17\linewidth}>{\raggedright\arraybackslash}p{0.33\linewidth}>{\raggedright\arraybackslash}p{0.24\linewidth}>{\raggedright\arraybackslash}p{0.19\linewidth}@{}}\toprule
setting & value behind the main numbers & swept & result of the sweep (Table~\ref{tab:sweep})\\\midrule
LoRA rank per task & \rev{16 on $q,v$ (8 under O-LoRA's recipe)} & 8, 16, 32 & 16 gains 0.3, 32 loses\\
learning rate & $10^{-3}$ & $3\times10^{-4}$, $10^{-3}$ & $10^{-3}$\\
schedule & \rev{linear decay, 3\% warmup (constant under O-LoRA's recipe)} & constant, linear or cosine decay with 3\% warmup & linear; cosine within 0.2\\
effective batch & \rev{32 (64 under O-LoRA's recipe)} & 32, 64 & 32\\
epochs per task & \rev{10 (1 under O-LoRA's recipe, MNLI 2)} & 1, 5, 10, 20, 30 & App.~\ref{app:prefix}\\
routing depth & $0.75L$ & $0.25L$, $0.5L$, $0.75L$, $L$ & Fig.~\ref{fig:exp0}\\
sketch rank & 32 & 4, 8, 16, 32, 64 & 32\\
sketch fit inputs & 1{,}000 per task & 1{,}000 to all & no change\\
overlap floor for sharing candidates & 0.50 & -- & --\\
help threshold $\tau$ & 10 points (t5-large), 5 (Qwen3.5-4B) & -- & --\\
check set & 200 training inputs & -- & --\\
minimum slice rank & 2 & -- & --\\\bottomrule
\end{tabular}
\caption{Every setting, the value behind the main numbers, and what was swept. The optimizer and rank sweeps ran on order 7 at five epochs with the task name removed, one expert per task.}\label{tab:settings}\end{table*}
\paragraph{Prompts.} Example with the task name (the released protocol) and without (our main setting):
\begin{quote}\small\texttt{Task:NLI\\Dataset:RTE\\What is the logical relationship between the "sentence 1" and the "sentence 2"? Choose one from the option.\\Option: contradiction, entailment\\sentence 1: ...\\sentence 2: ...\\Answer:}\end{quote}
Our runs drop the first two lines. The instruction and the option list stay, since they are the task.
\paragraph{MNLI.} Trained for two epochs in the one-epoch setting, following O-LoRA's released script; all other tasks one epoch. Flat epoch counts in the budget study.

\section{Router details}\label{app:router}
\begin{figure}[t]\centering\includegraphics[width=\columnwidth]{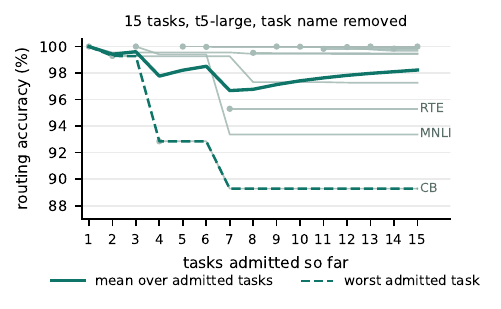}
\caption{\revr{Routing accuracy of each task as tasks are added, order 7. Thin lines: one task each, from the step its sketch is added. A task's curve can change only when a new sketch claims some of its inputs.}}\label{fig:drift}\end{figure}

\begin{figure*}[t]\centering\includegraphics[width=\linewidth]{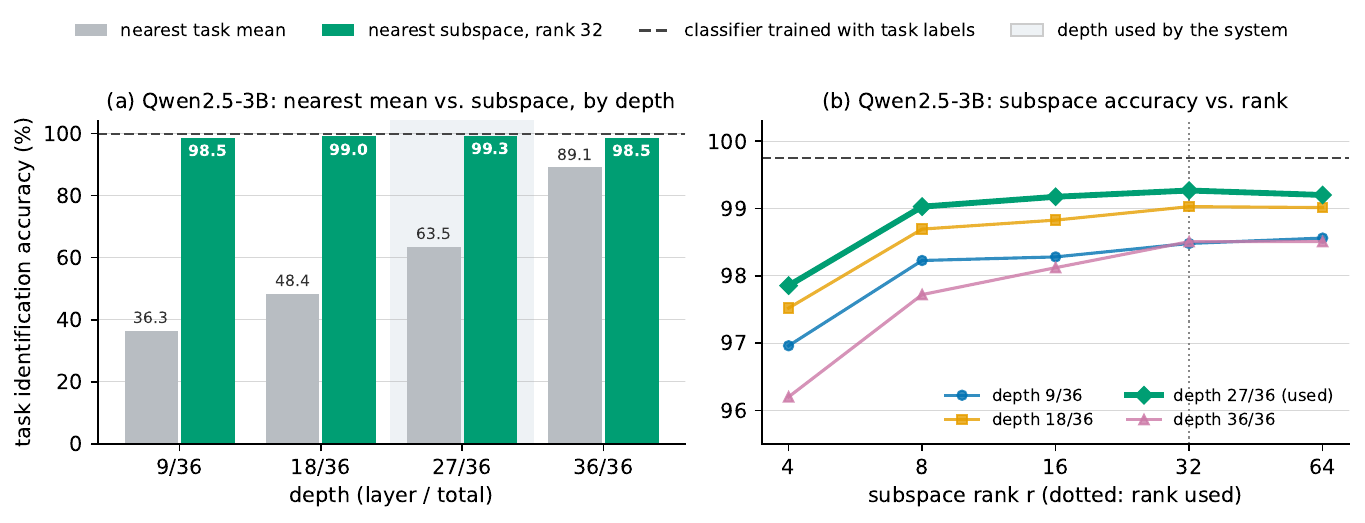}
\caption{The pilot: frozen Qwen2.5-3B, 5 tasks, 3 seeds, instruction-only prompts.}\label{fig:exp0qwen25}\end{figure*}

\paragraph{Full comparison.} \revr{Table~\ref{tab:routers-full} adds accuracy with the task name in the prompt and the nearest task mean. The Latent-LoRA router in both tables is} reimplemented as its paper specifies (Sec.~3.3, App.~C.3) on the same frozen t5-large with the benchmark's prompts: the mean of the token embeddings, one 5-component Gaussian mixture per task fit on all of the task's training inputs and initialized by K-means, one covariance shared by all tasks with ridge 0.01, refit when a task arrives. In its system the posterior blends adapters; here its argmax is scored as a decision. Its paper \revr{plots the probability its router gives the correct task but} reports no routing accuracy, so the row is not validated against the original; the end-to-end comparison is Table~\ref{tab:main}. \revr{The nearest task mean reaches 31.3\% here and 35.5\% in Fig.~\ref{fig:exp0}, which averages three draws of the fit inputs: the mean is sensitive to the draw, the subspace is not. Fig.~\ref{fig:drift} shows each task's routing accuracy as tasks are admitted.}
\begin{table*}[t]\centering\small
\revr{\begin{tabular}{lcccccc}\toprule
Router & training-free & no old data & accuracy & worst task & moved & with name\\\midrule
Nearest task mean & $\checkmark$ & $\checkmark$ & 31.3 & 0.0 & 0 & 38.4\\
Sketch router (ours) & $\checkmark$ & $\checkmark$ & 98.3 & 90.5 & 0 & 98.7\\
Latent-LoRA router, embedding layer & $\checkmark$ & $\checkmark$ & 98.1 & 80.4 & 747 & 99.9\\
Gate trained on all tasks' features & $\times$ & $\times$ & 99.6 & 97.8 & 572 & 99.8\\\bottomrule
\end{tabular}}\caption{\revr{All routers on frozen t5-large, mean over the three orders. Columns as in Table~\ref{tab:routers}, with the task name removed. With name: accuracy with the task name in the prompt. Moved: out of 522{,}058, 397{,}363, and 385{,}508 earlier-task inputs on the three orders. Inputs that the new task's own sketch claims are not counted here. They are the routing forgetting of Sec.~\ref{sec:forget}.}}\label{tab:routers-full}\end{table*}
\begin{figure*}[t]\centering\includegraphics[width=\linewidth]{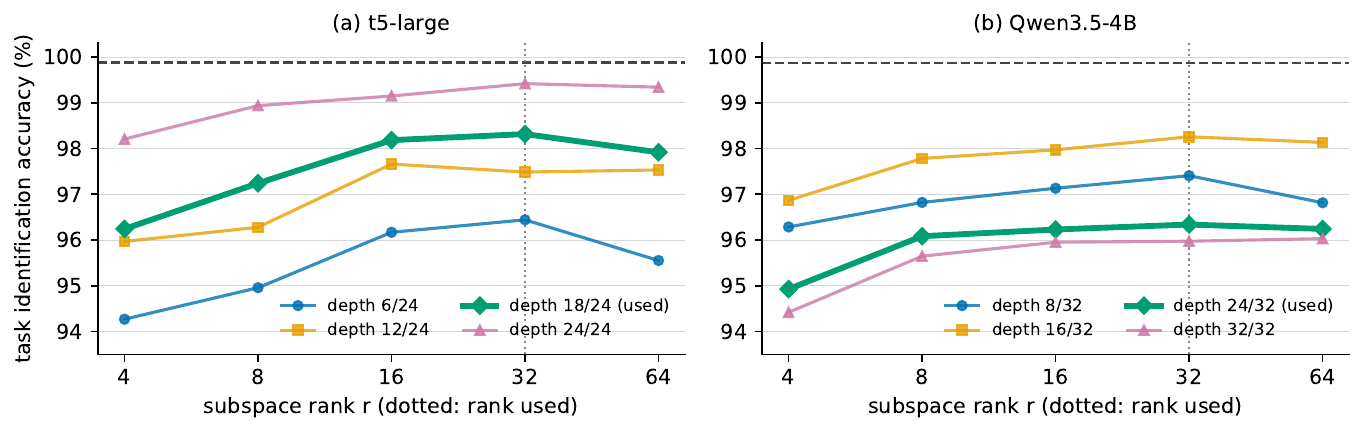}
\caption{\revr{Subspace accuracy over rank, same runs as Fig.~\ref{fig:exp0}: (a) t5-large, (b) Qwen3.5-4B. One line per depth, the used depth drawn heavier and the used rank dotted. Dashed: the trained classifier. The vertical axes are zoomed.}}\label{fig:exp0rank}\end{figure*}
\paragraph{Sketch sample size.} On one order, sketches from 1{,}000, 2{,}000, 4{,}000, and all training examples per task route between 98.0 and 98.4 per task; rank 64 does not improve on rank 32.
\paragraph{Router cost by budget and order.} \rev{Accuracy with the task identity given} minus routed accuracy, generation, task name removed, \rev{final settings. Isolation: 0.35, 0.50, 0.29 at one epoch; 0.62, 0.62, 0.39 at ten. Sharing: 0.28, 0.31, 0.22 at one epoch; 0.30, 0.25, 0.37 at ten. Qwen3.5-4B, final settings, one epoch: isolation 0.62, 0.63, 0.70; sharing 0.42, 0.70, 0.61.}
\paragraph{Routing at the last layer.} Fig.~\ref{fig:exp0} says the last layer of t5-large routes slightly better than $0.75L$. \rev{Under O-LoRA's recipe,} we re-routed the isolation checkpoints with sketches refit at layer 24 and nothing else changed, over the same three orders. Routing accuracy moves from 98.3 to 99.4\% per task. The routed average is unchanged at one epoch (76.5) and moves from 81.2 to 81.4 at ten, forgetting from 0.2 to 0.1, and the gap to \rev{the task identity} at ten epochs from 0.4 to 0.2. We keep $0.75L$ in every table.
\paragraph{The 5-task sweeps.} Fig.~\ref{fig:exp05} repeats \revr{Figs.~\ref{fig:exp0} and~\ref{fig:exp0rank}} on five tasks (AG News, Amazon, Yelp, DBpedia, Yahoo), the classic 5-task sequence, with 1{,}000 fit and 500 routed training inputs per task. With five well-separated tasks the mean does better than with fifteen (56.8\% at $0.75L$ on t5-large, 94 to 97\% on Qwen3.5-4B) and the subspace is above 99\% at every depth on both backbones. Fig.~\ref{fig:exp0qwen25} is the original pilot on frozen Qwen2.5-3B with our instruction-only prompt format, which fixed the depth and rank used everywhere else: the mean reaches 36.3, 48.4, 63.5, and 89.1\% at the four depths, the subspace 98.5 to 99.3\%, the trained classifier 99.65 to 99.75\%.
\begin{figure*}[t]\centering\includegraphics[width=\linewidth]{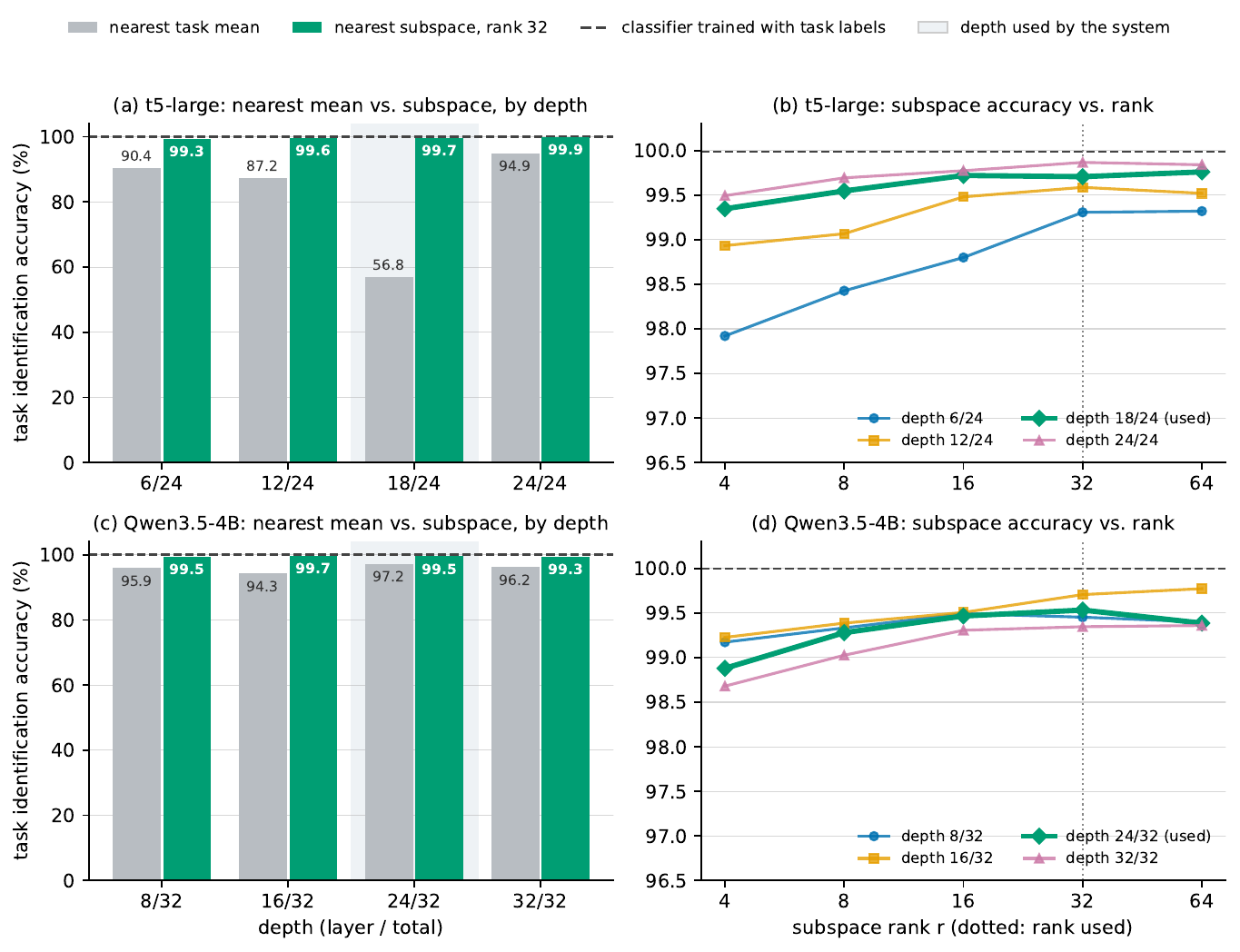}
\caption{\revr{Figs.~\ref{fig:exp0} and~\ref{fig:exp0rank}} on five tasks, 3 seeds, benchmark prompts with the task name removed. Top: t5-large; bottom: Qwen3.5-4B.}\label{fig:exp05}\end{figure*}
\paragraph{Other backbones.} Table~\ref{tab:exp0-backbones} repeats the sweep of Fig.~\ref{fig:exp0} on backbones from four families, base and instruction-tuned, with the same protocol: 15 tasks, task name removed, sketches fit on 1{,}000 training inputs per task, the full test splits routed, three seeds, rank 32, the router's rule. The subspace is between 94.8 and 100\% at every depth on every backbone, and at its best depth within two points of a classifier \rev{trained to predict the task}; the mean ranges from 35.5 to 96.8\%. The two kinds of network differ in where the subspace is best. The two T5 encoders are best at the last layer. Every decoder is best in the first half of the network, at $0.25L$ or $0.5L$, and the last layer is usually its worst. The mean goes the other way: it rises with depth on the Qwen2.5, Qwen3, Llama, and Gemma-4-E4B models, stays near 90\% at every depth on the two Qwen3.5 models, and falls on Gemma-4-12B, so a mid-depth reading is where the two rules separate most.
\begin{table*}[t]\centering\small
\resizebox{\linewidth}{!}{\begin{tabular}{llccccccccccc}\toprule
 & & & \multicolumn{4}{c}{subspace, $r=32$} & \multicolumn{4}{c}{task mean} & classifier\\
\cmidrule(lr){4-7}\cmidrule(lr){8-11}
Backbone & kind & $L$ & $0.25L$ & $0.5L$ & $0.75L$ & $1.0L$ & $0.25L$ & $0.5L$ & $0.75L$ & $1.0L$ & best\\\midrule
t5-small & encoder & 6 & 96.5 & 97.2 & 97.8 & \textbf{98.8} & 86.6 & 86.7 & 86.2 & 91.4 & 99.7\\
t5-large & encoder & 24 & 96.4 & 97.5 & 98.3 & \textbf{99.4} & 84.2 & 77.9 & 35.5 & 91.3 & 99.9\\
Qwen2.5-0.5B & decoder & 24 & 97.0 & \textbf{97.8} & 97.2 & 94.8 & 41.4 & 49.7 & 67.8 & 83.1 & 99.6\\
Qwen2.5-3B & decoder & 36 & \textbf{98.1} & 97.7 & 98.1 & 97.3 & 55.8 & 66.5 & 75.3 & 82.5 & 99.7\\
Qwen3-4B & decoder & 36 & 97.9 & \textbf{98.4} & 97.4 & 97.5 & 48.1 & 55.7 & 79.8 & 88.5 & 99.9\\
Qwen3.5-4B & decoder & 32 & 97.4 & \textbf{98.3} & 96.3 & 96.0 & 90.5 & 90.2 & 91.8 & 90.7 & 99.9\\
Qwen3.5-9B & decoder & 32 & 98.2 & \textbf{98.8} & 98.0 & 97.6 & 90.0 & 88.1 & 91.4 & 90.4 & 100.0\\
Llama-3.1-8B-Instruct & decoder & 32 & \textbf{98.4} & 98.3 & 96.7 & 96.6 & 57.5 & 72.5 & 87.6 & 92.3 & 99.9\\
Gemma-4-E4B-it & decoder & 42 & 98.1 & \textbf{100.0} & 99.7 & 99.8 & 90.8 & 94.4 & 94.6 & 96.8 & 100.0\\
Gemma-4-12B-it & decoder & 48 & 98.2 & \textbf{99.9} & 99.8 & 99.5 & 89.9 & 89.9 & 85.3 & 82.1 & 100.0\\
\bottomrule\end{tabular}}
\caption{\revr{Task identification accuracy across backbones (\%, averaged over tasks): the subspace router and the nearest task mean at four depths, and a classifier trained to predict the task at its best depth. Bold: the depth where the subspace is highest. Same protocol as Fig.~\ref{fig:exp0}.}}\label{tab:exp0-backbones}\end{table*}

\paragraph{Unseen-task detection.} Minimum residual as the score, each task held out in turn, mean over the three orders: AUROC 0.94 with the task name, 0.93 without; false-alarm rate at 95\% detection 17\% and 18\%.

\section{Every budget}\label{app:prefix}
\begin{figure}[t]\centering\includegraphics[width=\columnwidth]{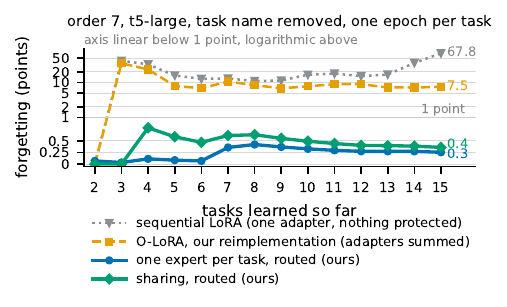}
\caption{\revr{Forgetting after each task, Table~\ref{tab:main}'s measure computed after every step, on a capped evaluation of 1{,}500 test inputs per task so that all four lines share one protocol. O-LoRA ends at 72.6 accuracy against its published 69.6.}}\label{fig:forg}\end{figure}
\rev{Table~\ref{tab:allbudgets} lists every run behind the main text and the budget figure, task name removed, two recipes: O-LoRA's exact training recipe (constant learning rate $10^{-3}$, effective batch 64, rank 8 per task) and the final settings (learning rate $10^{-3}$ with linear decay and 3\% warmup, effective batch 32, rank 8 or 16). Each cell is accuracy / forgetting on the full test splits; the last column is the number of experts per order.}
\begin{table*}[t]\centering\small
\resizebox{\linewidth}{!}{\begin{tabular}{llcccccc}\toprule
Recipe & Method & epochs & order 7 & order 8 & order 9 & mean & experts\\\midrule
O-LoRA's recipe & one expert per task & 1 & 76.6 / 0.2 & 76.2 / 0.2 & 76.6 / 0.2 & \textbf{76.5} / 0.2 & 15\\
O-LoRA's recipe & one expert per task & 5 & 80.6 / 0.2 & 80.9 / 0.2 & 80.9 / 0.1 & \textbf{80.8} / 0.2 & 15\\
O-LoRA's recipe & one expert per task & 10 & 81.3 / 0.2 & 81.5 / 0.2 & 80.8 / 0.1 & \textbf{81.2} / 0.2 & 15\\
O-LoRA's recipe & one expert per task & 20 & 81.9 / 0.2 & 81.6 / 0.2 & 81.5 / 0.1 & \textbf{81.7} / 0.2 & 15\\
O-LoRA's recipe & one expert per task & 30 & 80.9 / 0.2 & 80.9 / 0.2 & 81.4 / 0.1 & \textbf{81.1} / 0.2 & 15\\
O-LoRA's recipe & sharing & 1 & 79.3 / 0.3 & 79.5 / 0.4 & 79.3 / 0.4 & \textbf{79.4} / 0.4 & 13/12/12\\
O-LoRA's recipe & sharing & 5 & 81.2 / 0.6 & 80.9 / 0.6 & 81.5 / 0.3 & \textbf{81.2} / 0.5 & 12/12/12\\
O-LoRA's recipe & sharing & 10 & 81.5 / 0.7 & 80.8 / 0.5 & 80.9 / 0.9 & \textbf{81.1} / 0.7 & 12/12/12\\
O-LoRA's recipe & sharing & 20 & 81.4 / 0.7 & 81.5 / 0.4 & 81.6 / 0.6 & \textbf{81.5} / 0.6 & 12/13/12\\
O-LoRA's recipe & sharing & 30 & 80.4 / 0.8 & 81.1 / 0.8 & 81.3 / 0.6 & \textbf{80.9} / 0.7 & 13/12/12\\
\midrule
\rev{final settings, rank 8} & one expert per task & 5 & 81.3 / 0.2 & 80.8 / 0.1 & 81.1 / 0.1 & \textbf{81.1} / 0.2 & 15\\
\rev{final settings, rank 8} & one expert per task & 10 & 81.9 / 0.2 & 81.6 / 0.2 & 82.1 / 0.1 & \textbf{81.9} / 0.2 & 15\\
\rev{final settings, rank 16} & one expert per task & 1 & 77.2 / 0.2 & 77.2 / 0.2 & 77.2 / 0.2 & \textbf{77.2} / 0.2 & 15\\
\rev{final settings, rank 16} & one expert per task & 5 & 81.7 / 0.2 & 81.4 / 0.1 & 82.2 / 0.1 & \textbf{81.8} / 0.2 & 15\\
\rev{final settings, rank 16} & one expert per task & 10 & 82.4 / 0.2 & 82.1 / 0.2 & 82.3 / 0.1 & \textbf{82.3} / 0.2 & 15\\
\rev{final settings, rank 16} & one expert per task & 20 & 82.2 / 0.3 & 81.8 / 0.1 & 82.0 / 0.2 & \textbf{82.0} / 0.2 & 15\\
\rev{final settings, rank 16} & one expert per task & 30 & 81.6 / 0.2 & 81.3 / 0.2 & 81.5 / 0.2 & \textbf{81.4} / 0.2 & 15\\
\rev{final settings, rank 8} & sharing & 10 & 82.2 / 0.8 & 82.0 / 0.6 & 82.1 / 0.4 & \textbf{82.1} / 0.6 & 12/12/12\\
\rev{final settings, rank 16} & sharing & 1 & 80.0 / 0.5 & 79.6 / 0.4 & 80.2 / 0.3 & \textbf{79.9} / 0.4 & 12/12/12\\
\rev{final settings, rank 16} & sharing & 5 & 82.4 / 0.5 & 81.9 / 0.5 & 81.0 / 0.6 & \textbf{81.8} / 0.6 & 12/12/12\\
\rev{final settings, rank 16} & sharing & 10 & 81.8 / 0.6 & 82.7 / 0.4 & 82.5 / 0.4 & \textbf{82.3} / 0.5 & 12/12/12\\
\rev{final settings, rank 16} & sharing & 20 & 82.0 / 0.8 & 82.1 / 0.6 & 81.5 / 0.5 & \textbf{81.8} / 0.6 & 12/12/12\\
\rev{final settings, rank 16} & sharing & 30 & 81.6 / 0.7 & 81.4 / 0.7 & 81.7 / 0.6 & \textbf{81.5} / 0.7 & 12/12/12\\
\bottomrule
\end{tabular}}\caption{All budgets under both recipes, t5-large, 15 tasks, \rev{task name removed}. Order 7 is O-LoRA's released long sequence; order 8 is the sequence Latent-LoRA and GainLoRA call Order 3; order 9 begins with MultiRC and BoolQ.}\label{tab:allbudgets}\end{table*}
\rev{\paragraph{Forward and backward transfer.} Table~\ref{tab:fwtbwt} adds the two metrics SAPT reports next to accuracy and forgetting. Backward transfer is the mean over earlier tasks of final accuracy minus accuracy right after the task was learned; forward transfer is the mean over tasks of accuracy right after learning inside the sequence minus accuracy when trained alone, for which our reference is one expert per task at the same budget and optimizer, so isolation's forward transfer is zero by construction and sharing's is the gain of joining an existing expert.}
\begin{table*}[t]\centering\small
\resizebox{\linewidth}{!}{\begin{tabular}{lcccc}\toprule
Method, t5-large, 15 tasks, task name removed & avg acc & forgetting & FWT & BWT\\\midrule
Sequential LoRA (SAPT's table) & 9.7 & 78.6 & $+0.8$ & $-73.4$\\
Replay (SAPT's table) & 71.3 & 13.1 & $+1.3$ & $-12.2$\\
LFPT5 (SAPT's table) & 67.0 & 13.9 & $+2.5$ & $-12.8$\\
EPI (SAPT's table) & 75.2 & 1.6 & $-0.8$ & $-1.4$\\
O-LoRA (SAPT's table) & 69.2 & 7.0 & $-8.2$ & $-4.1$\\
GORP~\cite{gorp} & 76.0 & -- & -- & $-4.3$\\
SAPT-Prompt~\cite{sapt} & 79.1 & 1.7 & $+3.3$ & $-1.5$\\
SAPT-LoRA~\cite{sapt} & 82.0 & 1.5 & $+1.9$ & $-1.3$\\\midrule
\method{} one expert per task, O-LoRA's recipe, 1 epoch & 76.5 & 0.2 & 0.0 & $-0.1$\\
\method{} sharing, O-LoRA's recipe, 1 epoch & 79.4 & 0.4 & $+3.2$ & $-0.3$\\
\method{} one expert per task, final settings, rank 8, 10 epochs & 81.9 & 0.2 & 0.0 & $-0.2$\\
\method{} sharing, final settings, rank 8, 10 epochs & 82.1 & 0.6 & $+0.7$ & $-0.6$\\
\method{} one expert per task, final settings, rank 16, 10 epochs & 82.3 & 0.2 & 0.0 & $-0.2$\\
\method{} sharing, final settings, rank 16, 10 epochs & 82.3 & 0.5 & $+0.4$ & $-0.5$\\\bottomrule
\end{tabular}}
\caption{\revr{Accuracy, forgetting, forward transfer (FWT), and backward transfer (BWT). Published rows are as reported by their authors, averaged over two orders, or three for GORP, and ``SAPT's table'' marks baselines SAPT re-ran. Our rows average three orders. A dash means no reported value. Methods that report neither transfer metric are only in Table~\ref{tab:main}.}}\label{tab:fwtbwt}\end{table*}

\rev{Qwen3.5-4B-Base, final settings, task name removed, three orders, accuracy / forgetting on the full test splits. One expert per task: 84.4 / 0.4 at one epoch (84.4, 84.5, 84.2), 83.5 / 0.5 at five (83.7, 83.7, 83.3), 83.2 / 0.5 at ten (83.6, 82.8, 83.4). Sharing: 84.4 / 0.4 at one epoch (84.6, 84.6, 84.0), 83.8 / 0.5 at five (83.7, 83.8, 83.8), 83.5 / 0.5 at ten (83.6, 83.5, 83.4), with 15 experts in every run. The frozen backbone with no adapter: 1.3 under generation and 62.2 under rank classification.} \rev{Our re-implementation of O-LoRA on order 7: 72.6 / 7.5 on t5-large with the task name removed (the run in Fig.~\ref{fig:forg}), 72.7 / 6.4 with the name present (mean of three seeds), and 80.2 / 3.8 on Qwen3.5-4B with the name present.}

\section{Ablations and design path}\label{app:abl}
\begin{table}[t]\centering\small\setlength{\tabcolsep}{4pt}
\begin{tabular}{@{}>{\raggedright\arraybackslash}p{0.55\columnwidth}cc@{}}\toprule
\rev{Sharing variant, accuracy / forgetting} & \rev{1 epoch} & \rev{10 epochs}\\\midrule
\rev{Final method} & \rev{80.0 / 0.5} & \rev{81.8 / 0.6}\\
\rev{Final method (3 orders)} & \rev{79.9 / 0.4} & \rev{82.3 / 0.5}\\
\rev{$-$ label-set check (3 orders)} & \rev{67.1 / 13.7} & \rev{59.7 / 23.6}\\
\rev{$-$ second check (geometry and labels decide)} & \rev{79.0 / 0.5} & \rev{82.0 / 0.6}\\
\rev{fixed slice rank 8} & \rev{79.2 / 0.5} & \rev{82.3 / 0.6}\\
\rev{$+$ InfLoRA-style projected slice} & \rev{79.2 / 0.2} & \rev{82.0 / 0.4}\\\bottomrule
\end{tabular}\caption{\rev{Ablations of sharing under the final settings, t5-large, task name removed, full test splits, accuracy / forgetting at one and ten epochs per task. Rows are order 7 unless marked; the label-check row and the second final-method row average the three orders.}}\label{tab:abl}\end{table}
\paragraph{Optimizer and rank sweep.} Table~\ref{tab:sweep}. Isolation, order 7, five epochs, task name removed, evaluation capped at 1{,}500 test inputs per task; \rev{O-LoRA's recipe is the control.} Cosine and linear decay are within 0.2 of each other, inside the spread of the small tasks. The linear-decay setting, learning rate $10^{-3}$ and effective batch 32, was then run on all three orders with the full test splits: 81.1 at five epochs and 81.9 at ten, against 80.8 and 81.2 under \rev{O-LoRA's recipe}, forgetting unchanged at 0.2. Rank 16 under the same setting reaches 82.3 at ten epochs (82.4, 82.1, 82.3 on the three orders).
\begin{table}[t]\centering\small\setlength{\tabcolsep}{4pt}
\begin{tabular}{@{}>{\raggedright\arraybackslash}p{0.4\columnwidth}ccc@{}}\toprule
learning rate, schedule & \begin{tabular}[b]{@{}c@{}}effective\\batch\end{tabular} & rank 8 & rank 16 / 32\\\midrule
$10^{-3}$, cosine decay & 32 & \textbf{81.7} & --\\
$10^{-3}$, linear decay & 32 & 81.5 & 81.8 / 81.3\\
$10^{-3}$, constant & 32 & 81.0 & --\\
$3\times10^{-4}$, constant & 64 & 80.8 & --\\
$3\times10^{-4}$, linear decay & 32 & 80.6 & --\\
$10^{-3}$, linear decay & 64 & 80.6 & --\\
$10^{-3}$, constant \rev{(O-LoRA's recipe)} & 64 & 80.3 & 80.7 / 80.2\\
$3\times10^{-4}$, constant & 32 & 80.2 & --\\
$3\times10^{-4}$, linear decay & 64 & 77.2 & --\\\bottomrule
\end{tabular}
\caption{Routed accuracy on order 7 at five epochs, task name removed, capped evaluation. Forgetting is 0.2 to 0.3 in every cell. The last row collapses on CB (45\%): too few steps at too low a rate for 250 examples.}\label{tab:sweep}\end{table}
\paragraph{Design path.} The first version fixed a joining task's rows to the top input directions of its own data, orthogonal to the earlier task's inputs, and trained only the output columns; it worked on t5-large (77.3 / 0.2) and underfit badly on the decoder (69.0 on Qwen3.5-4B against 83.0 for isolation). The second made the rows trainable with a projected gradient off a 95\% energy basis and leaked (75.4 / 2.1; MNLI fell from 90 to 62). The third tightened the basis to 99\% (79.0 / 0.2). \rev{Destructive joins between tasks with different answers appeared across orders and seeds of the third version; RTE joining MNLI's expert erased MNLI's neutral class, from 87\% to 0.2\%. They led to the label-set check, after which the projection made no difference and was removed.}

\section{Rank-classification metric}\label{app:rank}
All tables in the main text use generation with exact match. Under rank-classification, which scores each candidate label string, \rev{the two rows of Table~\ref{tab:main} read: isolation 82.5 / 0.2, sharing 82.5 / 0.5; our O-LoRA reimplementation is unchanged at 72.6.} Rank-classification runs 0 to 2 points above generation for our arms because it cannot produce a malformed answer.
\end{document}